\documentclass[10pt, a4paper, oneside]{article}
\usepackage[hidelinks]{hyperref}
\usepackage{jucs2e}
\usepackage{graphicx}
\usepackage{url}
\usepackage{ulem}
\usepackage{mathtools}
\usepackage{scalerel}
\usepackage{setspace}
\usepackage[strict]{changepage}
\usepackage{caption}
\usepackage[letterspace=-50]{microtype}
\usepackage{fontspec}
\usepackage{afterpage}
\usepackage{ragged2e}

\usepackage{titlesec}

\titleformat*{\section}{\Large\bfseries}
\titleformat*{\subsection}{\normalsize\bfseries}

\graphicspath{{./figures/}}

\usepackage[textwidth=8cm, margin=0cm, left=4.6cm, right=4.2cm, top=3.9cm, bottom=6.8cm, a4paper, headheight=0.5cm, headsep=0.5cm]{geometry}
\usepackage{fancyhdr}
\usepackage[format=plain, labelfont=it, textfont=it, justification=centering]{caption}
\usepackage{breakcites}
\usepackage{microtype}
 
\apptocmd{\frame}{}{\justifying}{}

\newcommand\papertitle{CETaD: Contradiction Extraction from Textual	Data using Siamese Network Embeddings}

\begin{document}

\title{{\fontsize{14pt}{14pt}\selectfont{\vspace*{-3mm}\papertitle\vspace*{-1mm}}}}

\author{{\bfseries\fontsize{10pt}{10pt}\selectfont{Amirhossein Derakhshan}} \\
   {\fontsize{9pt}{12pt}\selectfont{(School of Computer Engineering, Iran University of Science and Technology, Tehran, Iran\\
   \orcid{0009-0007-8410-6812}, 
   am.derakhshan@aut.ac.ir)}}
   \and
   {\bfseries\fontsize{10pt}{10pt}\selectfont{Hossein Rahmani}}\\
   {\fontsize{9pt}{12pt}\selectfont{(School of Computer Engineering, Iran University of Science and Technology, Tehran, Iran \\
   \orcid{0000-0003-2988-6178}, 
   h\_rahmani@iust.ac.ir)}}
}

\label{first}
\maketitle

{\fontfamily{ptm}\selectfont
\begin{abstract}
{\fontsize{9pt}{9pt}\selectfont{\vspace*{-2mm}
Contradiction extraction from textual data has important applications in fake news detection, rumor identification in social media, and verification of factual claims in scientific texts. Although contradiction detection between two sentences has been studied as a subfield of Natural Language Inference (NLI), and various models have been developed, applying these models to extract contradictory sentence pairs from large text corpora remains unexplored. In this paper, we propose CETaD, a method which first trains a siamese network on NLI datasets. Secondly, the trained Siamese network is used to embed the sentences of the target corpus. Finally, by selecting a set of representative points in the embedding space and comparing sentence embeddings with these representative points, contradictory sentence pairs are efficiently extracted. Numerical results show that the pairs retrieved by CETaD are contradictory with a probability of over 85\%. Furthermore, a more rigorous evaluation of CETaD was conducted by constructing a dedicated corpus using fact-checking datasets. To assess its performance in real-world applications, CETaD was applied to abstracts of medical research papers from PubMed. In addition to extracting contradictory sentence pairs in this domain, the retrieved sentences were further evaluated using a large language model.}}
\end{abstract}}

{\fontfamily{ptm}\selectfont
}

{\fontfamily{ptm}\selectfont
\begin{category}
{\fontsize{9pt}{9pt}\selectfont{
}}
\end{category}}

{\fontfamily{ptm}\selectfont
\begin{doi}
{\fontsize{9pt}{9pt}\selectfont{
}}
\end{doi}}

\section{Introduction}

Detecting contradictions between two sentences is a fundamental task in Natural Language Processing (NLP). In formal logic, a contradiction between two statements implies that there exists no possible situation in which both can be true simultaneously. In other words, if the first statement is true, the second must necessarily be false. However, in NLP, such a strict condition is rarely encountered. Therefore, contradiction is often interpreted as a significant reduction in the likelihood that both statements can be true at the same time \cite{li2017contradiction,de2008finding,pielka2023generating}.

Contradiction detection has a wide range of applications across domains
such as medicine, economics, politics, and legal. In the medical domain, identifying
contradictions helps prevent the expansion of knowledge based on
inaccurate information \cite{tawfik2018automated}. In this domain, contradiction detection can also
be applied to monitor compliance with clinical guidelines   \cite{romanov-shivade-2018-lessons}. In politics, contradiction detection can be effective in uncovering conflicting claims made by politicians and election candidates \cite{de2008finding}. In the economic sector, the presence of contradictory information in reports can lead to financial losses and even bankruptcy of companies \cite{deusser2023contradiction}. In the legal domain, contradiction detection can prevent the assignment of duties to actors lacking the required qualifications \cite{derakhshan2025codal}. Contradiction detection also has applications in tasks such as rumor detection in social media \cite{lendvai2016contradiction}, fake news detection \cite{sadeghi2022fake}, dialogue modeling \cite{nie2021like}, recommender systems \cite{zhu2021recommender} and question answering \cite{mishra2021looking}. Even beyond the importance of such domain-specific applications, detecting contradictions between two sentences inherently requires a deep semantic understanding of their meaning. Therefore, advancements in contradiction detection models indicate an improved ability of machines to comprehend the meaning of sentences \cite{tawfik2018automated}.

Natural Language Inference (NLI) is a subfield of NLP that aims to determine the logical relationship between two sentences, referred to as the premise and the hypothesis \cite{sifa2019towards}. NLI has attracted significant attention in natural language processing, and numerous datasets\cite{snli,mnli,sick,anli,scitail,docnli,contractnli, farstail} and models \cite{sha2016reading,ghaeini2018dr,tay2018compare} have been developed for it. In NLI, the relationship between two sentences, in addition to contradiction, can also be entailment or neutral. An entailment relationship means that if the premise is true, the hypothesis must also be true-in other words, the hypothesis can be inferred from the premise. A neutral relationship indicates that both sentences may be true or false independently of one another \cite{gubelmann2024capturing}. In this paper, we propose a method called CETaD, which employs siamese networks trained on NLI datasets to extract contradictory sentences from textual corpora in a manner that is both time and computation efficient.

Siamese networks are a type of neural network widely used in computer vision \cite{nandy2020survey,fatima2022siamese,ks2025keypoint}, text classification \cite{he2025text,zhou2025enhancing,menad2023new}, and audio processing \cite{manocha2018content}, particularly for tasks that involve comparing or classifying two inputs. In these networks, the first step involves two identical subnetworks, both in terms of architecture and weight parameters, which are responsible for embedding the inputs. Afterwards, the similarity of these embeddings is either directly compared, or a multilayer perceptron (MLP) is trained to classify the two inputs \cite{chicco2021siamese}.

In the following, the Related Work section reviews prior studies on contradiction detection. The Proposed Method section describes the CETaD approach. The Empirical Results section presents the outcomes obtained from CETaD, and the Conclusions and Future Work section provides a summary along with possible directions for future research.
\section{Related Work}

\begin{figure}[h]
	\includegraphics[width=\textwidth]{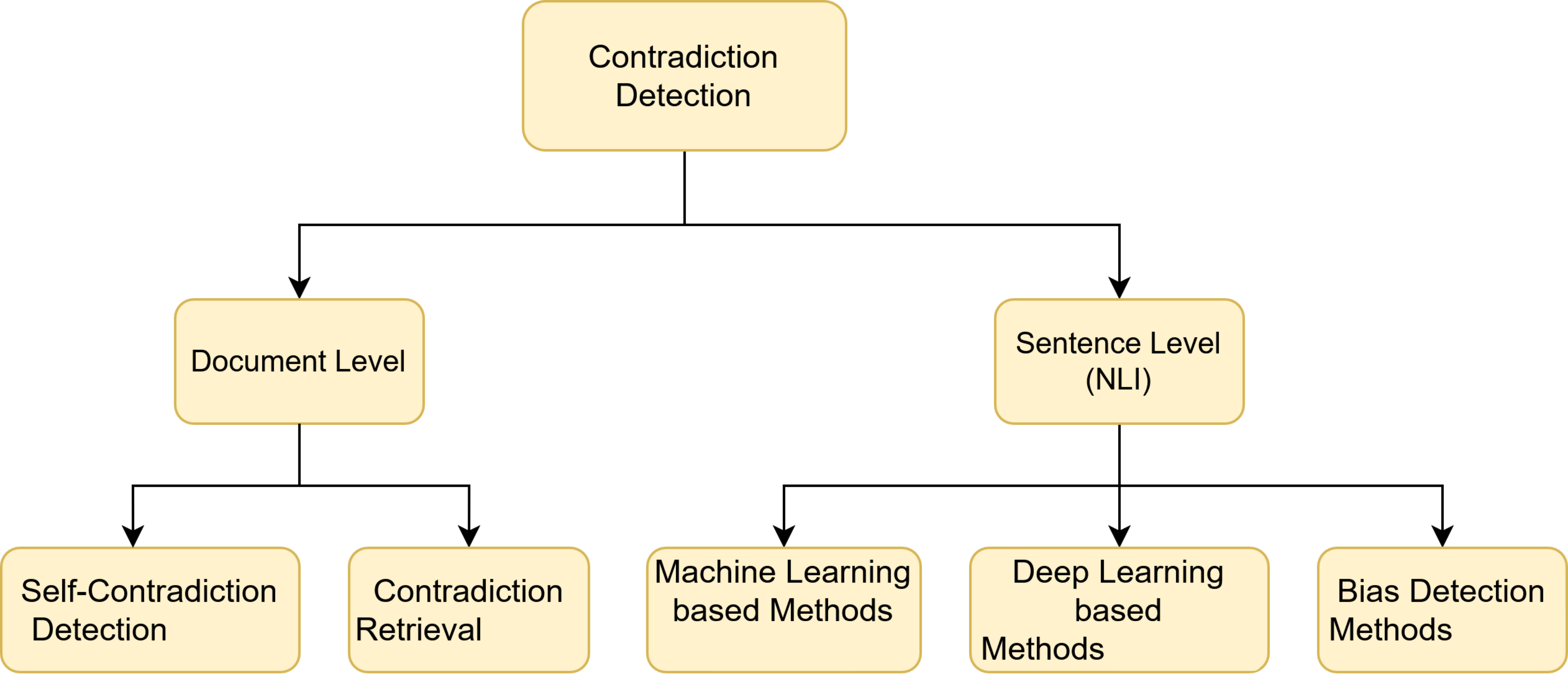}
	\centering
	\captionsetup{font=small}
	\caption{\fontsize{10pt}{11pt}\selectfont{\itshape{Categorization of Related Work on Contradiction Detection.}}}
	\label{relatedwork}
\end{figure}

In this section, we review the related work conducted in the field of contradiction detection, which can be categorized into two groups: document level and sentence level. Figure \ref{relatedwork} illustrates a categorization of the existing approaches in this area.

\subsection{Document Level Contradiction Detection Methods}
Although contradiction detection between sentence pairs has been extensively studied within the scope of NLI, research on identifying contradictions within an entire text corpus or a single document remains very limited.

Self-contradiction detection methods aim to determine whether or not contradictions exist within a single document. The input to these methods is a textual document, and the output specifies whether any sentence in the document contradicts another sentence within the same document. Hsu et al \cite{wikicontradiction} investigated the presence of self-contradictions in textual documents. They utilized Wikipedia articles containing self-contradiction tags, along with NLI datasets, to train a model capable of identifying whether a document includes contradictory sentence pairs. Li et al \cite{contradoc} studied self-contradiction detection using large language models (LLMs). They employed LLMs to construct a synthetic dataset in which certain documents contain self-contradictions, and subsequently used the LLMs to detect such contradictions.

Contradiction retrieval methods aim to retrieve contradictory sentences given an input sentence. Wachsmuth et al \cite{counterargument} proposed a method to retrieve the best counterargument for a given argument. They introduced a metric composed of similarity and dissimilarity and evaluated their approach using debates from the idebate.org web portal.
Zu et al. \cite{sparsecl}, based on the assumption that contradiction between two sentences implies high similarity in most parts and differences in certain aspects, fine-tuned language models such that embeddings of contradictory sentences are similar in most dimensions but differ in some, which makes the difference vector of the embeddings of two contradictory sentences sparse. These embeddings, along with sparsity measures, were then used to retrieve contradictory sentences for a given input.

\subsection{Sentence Level Contradiction Detection Methods}
In this section, we review the studies conducted in the field of Natural Language Inference as well as those focusing on contradiction detection at the sentence-pair level, which can be categorized into three groups: machine learning-based methods, deep learning-based methods, and bias detection methods.

Machine learning-based methods for NLI typically rely on extracting hand-designed features or applying statistical approaches such as TF-IDF and Bag of Words to represent sentences, followed by training a classifier on the engineered features to determine sentence relations. Marneffe et al \cite{de2008finding}  categorized contradictions into the groups of antonym, negation, numeric, factive, structural, lexical, and word knowledge. They classified the first three as easy due to their relatively straightforward detection, while the remaining categories were considered hard as they require deeper semantic understanding. In their approach, sentences are first converted into graphs using a dependency parser. Each node in the premise graph is then aligned to a node in the hypothesis graph or assigned to a null node. Events appearing only in one of the two sentences are disregarded. Finally, features such as sentence sentiment, numeric mismatches, structural properties, and other indicators are extracted, and a classifier is trained to detect contradictions.
Rahimi et al \cite{rahimi2023neuro} trained a classifier by extracting features including sentence sentiment, sentence similarity, comparison of named entities, sentence length comparison, and others. In addition, they applied association rule mining on these features to derive explicit rules indicating the presence of contradictions between sentence pairs.
Harabagiu et al \cite{harabagiu2006negation} besides feature engineering and classifier training, proposed an alternative approach: first, negation is removed from one sentence, after which entailment detection between the two sentences is applied to identify contradictions.

Deep learning-based methods aim to automatically extract features, rather than relying on manual feature engineering. These approaches leverage neural networks to capture the semantic representations of sentences, generating sentence embeddings that are then used for classification. Dueber et al \cite{deusser2023contradiction} applied various versions of BERT to contradiction detection in financial reports. By fine-tuning general-purpose models such as BERT and RoBERTa, as well as domain-specific models trained on financial texts, they found that the general-purpose models outperformed the domain-specific ones, largely due to their superior generalization capabilities.
Li et al \cite{li2017contradiction} highlighted the issue that, in pretrained word embeddings, antonyms often appear close to each other due to their shared contexts. To address this, they developed word embeddings in which antonyms are positioned farther apart. Incorporating these embeddings into NLI models resulted in improved accuracy.
Zhang et al \cite{zhang2017natural} employed a siamese architecture to train their model. They used LSTM networks to encode sentences into vector representations, then combined these vectors through different fusion strategies. A neural network was subsequently trained on the fused representations to classify the relationship between the two sentences.
Chen et al \cite{chen2018neural} improved NLI model performance by extracting relationships related to the premise and hypothesis from knowledge graphs and incorporating them into the model. They also demonstrated that leveraging external knowledge can enhance the model's generalization capabilities, particularly in low-resource settings.
Wang et al \cite{wang2020knowledge} also investigated the use of external knowledge and its impact on NLI models.
Chen et al \cite{chen-etal-2017-enhanced} showed that their chain-based LSTM architecture achieves better performance than models with more elaborate designs. The model is composed of three main parts: input representation, local entailment analysis, and the integration of entailment signals. %%15
Mou et al \cite{mou-etal-2016-natural} performed sentence pair classification by leveraging graph neural networks and processing the dependency graphs of sentences.

Bias detection methods have shown that NLI datasets contain biases that can lead models to predict the correct relationship between sentences without truly understanding their meaning. Poliak et al \cite{poliak-etal-2018-hypothesis} trained a model using only the hypothesis sentences and found that it achieved significantly higher accuracy than a majority-vote baseline. This phenomenon arises due to inherent biases in NLI datasets. For instance, the presence of words such as no, not, and sleep in many samples often triggers a contradiction label.
Belinkov et al \cite{belinkov-etal-2019-adversarial} developed models aimed at reducing the impact of such biases on predictions. They adjusted the loss function so that the model would be penalized if it could correctly predict the label using only the embedding representation of the hypothesis.
Stacy et al \cite{stacey2020avoiding} employed a method similar to that of Belikov et al. They used adversarial learning in an ensemble setting to train a model that avoids relying on biases in its predictions.

While machine learning-based methods do not require extensive computational resources, they generally do not capture the semantic aspects of sentences. Deep learning-based methods, on the other hand, consider sentence semantics but require large amounts of training data and substantial computational resources. Bias detection methods are not directly designed for predicting labels in NLI; however, leveraging their insights can lead to the development of NLI models with improved generalization capabilities.

\section{CETaD: Proposed Method}
\begin{figure}[h]
	\includegraphics[width=\textwidth]{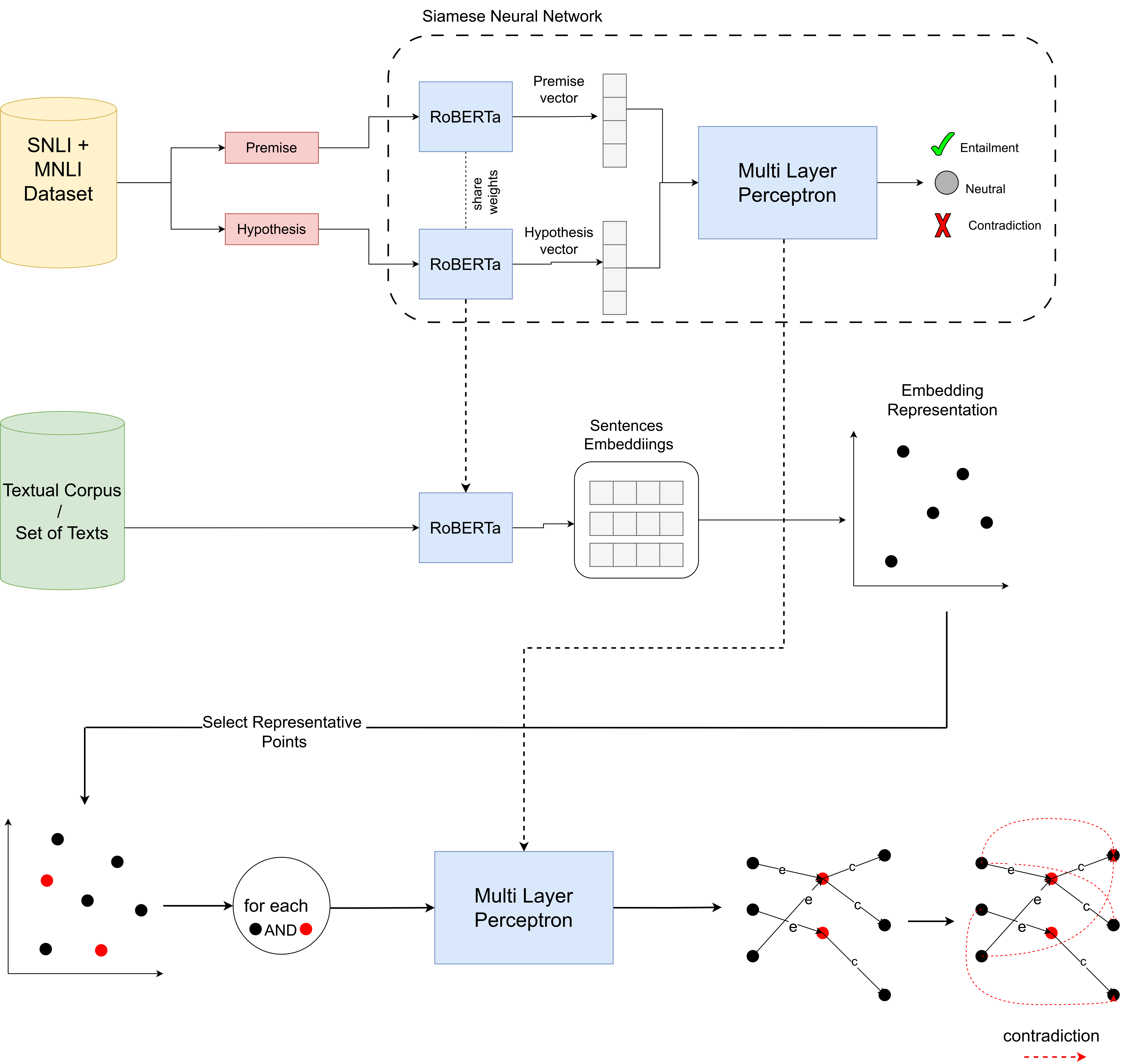}
	\centering
	\captionsetup{font=small}
	\caption{\fontsize{10pt}{11pt}\selectfont{\itshape{CETaD architecture: A Siamese neural network is trained on NLI datasets. Sentences from the textual corpus are embedded using the RoBERTa model finetuned within the Siamese network. Representative points are then selected in the embedding space. By comparing sentence embeddings with these representative points, pairs of contradictory sentences are extracted.}}}
	\label{diagram}
\end{figure}

In this section, we introduce the proposed method of this paper, called CETaD. We first provide a formal definition of the problem. Then, we describe the siamese network employed in CETaD, followed by an explanation of how it is used to extract contradictory sentence pairs. In addition, we discuss the procedure for ranking the identified sentence pairs. Figure \ref{diagram} illustrates the architecture of the CETaD method.\footnote{All implementations and results are available at github.com/ahderakhshan/CETaD}

\subsection{Problem Formulation}
Given a set of sentences as $Corpus = \{s_1, s_2, ..., s_n\}$, our goal is to retrieve the set $Contradictions = \{(s_i,s_j) | s_i  \text{ contradicts }  s_j\}$. Moreover, the contradiction relation between $s_i$ and $s_j$ can be formally represented as $s_i\rightarrow \lnot s_j$, which is equivalent to $s_j\rightarrow \lnot s_i$ and also equivalent to $\lnot(s_i \land s_j)$. Therefore, the ultimate goal is to retrieve the set Contradictions, as expressed in equation 1.
\begin{equation}
	Contradictions = \{(s_i,s_j)|s_i \rightarrow \lnot s_j\}
\end{equation}

\subsection{Train Siamese Network}
Considering the development of various NLI models for extracting contradictory sentence pairs, in the simplest case, every possible pair of sentences can be fed into an NLI model to determine the presence or absence of contradiction between them. However, to detect contradiction with this approach from a set containing $n$ sentences, we require $O(n^2)$ comparisons, which is by no means efficient in terms of time and computation.

In CETaD, the first step consists of training a siamese neural network on NLI datasets. For this purpose, a RoBERTa model is finetuned so that the embeddings of the premise and hypothesis sentences are obtained according to Equations (2) and (3).
\begin{equation}
	E_p = RoBERTa(premise)
\end{equation}
\begin{equation}
	E_h = RoBERTa(hypothesis)
\end{equation}
In Equations (2) and (3), $E_p$ and $E_h$ denote the embedding of the premise and hypothesis sentence, obtained through the finetuned RoBERTa in siamese network.

Subsequently, these two embeddings are combined according to Equation (4) and then passed to a multilayer perceptron (MLP). The MLP outputs the probability that each sentence pair belongs to one of the three classes-contradiction, entailment, or neutral-as defined in Equation (5).
\begin{equation}
	E_{p,h} = [E_p,E_h,|E_p - E_h|,E_p \odot E_h]
\end{equation}
\begin{eqnarray}
	p_{c,p,h} = Softmax(MLP(E_{p,h}))_c \nonumber \\
	c \in \{\text{C(Contradiction), E(Entailment), N(Neutral)}\}
\end{eqnarray}
In Equation (4), $E_{p,h}$ represents a vector constructed by concatenating the embedding of the premise sentence, the embedding of the hypothesis sentence, the absolute difference between the two embeddings, and their element-wise product. Prior studies have shown that incorporating the absolute difference and the element wise product significantly improves the performance of siamese networks compared to using only the premise and hypothesis embeddings. In Equation (5), $p_{c,p,h}$ denotes the probability that relation between premise $p$ and hypothesis $h$ belongs to class $c$. In classification tasks, the class with the highest probability is selected as the predicted label.

	\subsection{Contradiction Extraction from Textual Corpus}
Considering a textual corpus as a set of sentences it can be formally defined as $Corpus=\{s_1, s_2, ..., s_n\}$ 
CETaD utilizes the siamese network trained in the previous step to identify contradictory sentence pairs within this corpus in a time-efficient manner. To achieve this, the fine-tuned RoBERTa model within the siamese network is first employed to construct the set $Embeddings = \{E_1,E_2,...,E_n\}$ where $E_i=RoBERTa(s_i)$. This set contains the embeddings of each sentence from $Corpus$. In the subsequent step, $m$ representative points are selected in the embedding space, denoted as $Points = \{R_1,R_2,...,R_m\}$, and then the sets $Entailment_R$ and $Contradiction_R$ are constructed for each representative point according to Equations (6) and (7).
\begin{equation}
	Entailment_R = \{s_i | Softmax(MLP([E_i,R,|E_i-R|,E_i\odot R]))_E \geq e_{th}\}
\end{equation}
\begin{equation}
	Contradiction_R = \{s_i | Softmax(MLP([E_i,R,|E_i-R|,E_i \odot R]))_C \geq c_{th}\}
\end{equation}
In Equation (6), $Entailment_R$ represents all sentences that their embeddings have an entailment relationship with the representative point $R$ with a probability equal or greater than $e_{th}$. $e_{th}$ is one of the parameters of the CETaD method.
In Equation (7), $Contradiction_R$ denotes all sentences that their embeddings have a contradiction relationship with the representative point $R$ with a probability equal or greater than $c_{th}$. Similar to $e_{th}$, $c_{th}$ is also a tunable parameter of the CETaD method.

We then claim that if the embedding of sentence $s_i$, i.e., $E_i$, has an entailment relationship with the representative point $R$, and the embedding of sentence $s_j$, i.e., $E_j$, has a contradiction relationship with the representative point $R$, then the two sentences $s_i$ and $s_j$ are considered contradictory. Therefore, for each representative point, the set $Pairs_R$ is constructed according to Equation (8).
\begin{equation}
	Pairs_R = \{(s_i,s_j) \forall s_i \in Entailment_R \land s_j \in Contradiction_R \}
\end{equation}
In Equation (8), $Pairs_R$ refers to all contradictory sentence pairs identified using the representative point $R$. Since CETaD allows for the selection of $m$ representative points, the final set of all extracted contradictions is constructed by taking the union of all sentence pairs found, as defined in Equation (9).
\begin{equation}
	Contradictions = \bigcup_{i=1}^{m} Pairs_{R_{i}}
\end{equation}

But why is the claim that if $s_i$ has an entailment relationship with $R$ and $s_j$ has a contradiction relationship with $R$, then $s_i$ and $s_j$ are contradictory, valid? The entailment relationship can be logically represented by $s_i \rightarrow R$, That is $R$ follows from $s_i$. Similarly, the contradiction relationship between $s_j$ and $R$ can be represented by $s_j \rightarrow \lnot R$, which is equivalent to $R \rightarrow \lnot s_j$. Therefore, our claim can be logically expressed according to Equation (10).
\begin{equation}
	[(s_i \rightarrow R) \land (R \rightarrow \lnot s_j)] \rightarrow [s_i \rightarrow \lnot s_j]
\end{equation}
Equation (10) represents a tautological relationship, meaning that for all possible values of $s_i$, $s_j$ and $R$, its truth value is always true. This validates our claim.

In terms of time complexity, the CETaD model requires embedding the sentences only once, which can be performed in $O(n)$ time. Subsequently, each of the $m$ representative points is passed, along with each of the $n$ embedding, to the MLP network, which has a time complexity of $O(mn)$. This is significantly more efficient compared to comparing all possible sentence pairs, which has a time complexity of $O(n^2)$.

	\subsection{How to select representative points-}
Although CETaD does not impose any restriction on the number of representative points, we have adopted an approach that results in the generation of only a single representative point. This design choice minimizes the computational complexity of the method. To determine the representative points, we first search-based on Equations (11) and (12)-for the points that respectively maximize the probability of entailment and contradiction relationships with the sentence embeddings in the corpus. Accordingly, we select the points $R_e$ and $R_c$ using Equations (11) and (12).
\begin{equation}
	\arg\max_{R_{e}} \sum_{i=1}^{n} Softmax(MLP([E_i,R_e,|E_i-R_e|,E_i\odot R_e]))_E
\end{equation}
\begin{equation}
	\arg\max_{R_{c}} \sum_{i=1}^{n} Softmax(MLP([E_i,R_c,|E_i-R_c|,E_i\odot R_c]))_C
\end{equation}
After obtaining the points $R_e$ and $R_c$, selecting $R_e$ as the representative point significantly reduces the size of set $Contradiction_{R_{e}}$, while selecting $R_c$ as the representative point considerably reduces the size of set $Entailment_{R_{c}}$. Consequently, the number of extracted sentence pairs becomes very small or even zero. Therefore, both points $R_e$ and $R_c$ are used jointly, in accordance with Equation (13), to determine the representative point.
\begin{equation}
	R = \frac{\alpha R_c + \beta R_e}{\alpha + \beta}
\end{equation}
In Equation (13), the parameters $\alpha$ and $\beta$ are tunable and determine the relative contribution of points $R_e$ and $R_c$ in constructing the final representative point.

\subsection{Sorting the retrieved sentences}
After extracting the contradictory sentence pairs, a large number of pairs may be obtained. Therefore, it is necessary to sort the retrieved sentences. We employ three criteria for sorting the retrieved sentences, which will be explained in the following.
\begin{itemize}
	\item Similarity Score: We aim to prioritize sentence pairs with higher similarity between the two sentences, as contradictory sentences are typically similar to each other. Therefore, the first score is defined as $Similarity(s_1,s_2)$, where this similarity can refer to the semantic similarity of the sentences or simpler forms of similarity through measures such as Jaccard similarity.
	\item Bias Words Score: Words such as no, not, and neither are bias words that cause the model to have a prior tendency toward the contradiction class. To measure the degree of association between words and classes in NLP, the PPMI metric can be used. A higher PPMI value indicates a stronger association of the word with the class. PPMI is computed according to Equation (14). To reduce the priority of sentence pairs containing bias words, we define IMPC and IMPE score according to Equations (15) and (16).
	\begin{equation}
		PPMI(x,y) = max(\log_2 \frac{p(x|y)}{p(x)}, 0)
	\end{equation}
	\begin{equation}
		IMPC(s_1,s_2) = \frac{|s_2|}{\sum_{i=1}^{|s_2|}PPMI(word_i,Contradiction)+1}
	\end{equation}
	\begin{equation}
		IMPE(s_1,s_2) = \frac{|s_1|}{\sum_{i=1}^{|s_1|}PPMI(word_i,Entailment)+1}
	\end{equation}
	In Equations (15) and (16), we extract the values of $PPMI(word,Contradiction)$ and $PPMI(word,Entailment)$ from our training dataset. For words that are not present in the training data, a value of zero is assigned. Additionally, the reason for adding one in the denominator is to normalize this score to a range between 0 and 1. where a value of 1 indicates the lowest bias between the words of a sentence and the corresponding class, and lower values indicate that the sentence contains words with high bias toward the corresponding class.
\end{itemize}

\section{Empirical Results}
In this section, we evaluate the performance of CETaD. We begin by reporting the effectiveness of the trained Siamese network. Next, we provide a quantitative assessment of the retrieved sentence pairs. The retrieved sentence pairs have been evaluated in three ways. In the first approach, we considered the Siamese network as the ground truth. In the second approach, fact-checking datasets were utilized. Finally, to assess the performance of CETaD on real-world data, we applied it to medical abstracts available in PubMed and evaluated the retrieved sentences using large language models. Additionally, a qualitative interpretation of the results is also provided at the end.

\subsection{Siamese Network Performance}
We trained the siamese network using the SNLI \cite{snli} and MNLI \cite{mnli} datasets, and fine-tuned the  roberta-large\footnote{huggingface.co/FacebookAI/roberta-large} model within the siamese architecture. To mitigate overfitting, only the last six layers of RoBERTa were fine-tuned. On the test sets of SNLI and MNLI, the siamese network achieved an accuracy of 79.2\%, macro average precision of 79.4\%, macro average recall of 79.0\%, and macro average F1-score of 79.0\%.

\subsection{quantitative evaluation of the retrieved sentence pairs}
For evaluating CETaD, we utilize standard fact-checking datasets. Fact-checking is an established task in natural language processing whose objective is to verify the truthfulness of a given claim based on the information available in a corpus. Each claim is assigned one of three labels: Support, Refute, or NotInfo. The Support label indicates that the claim can be validated using evidence contained within the corpus. The Refute label signifies that the claim is contradicted by evidence in the corpus. Finally, the NotInfo label denotes that the corpus provides insufficient information to either support or refute the claim.
We assess CETaD using fact-checking datasets through two complementary evaluation strategies, which are detailed in the following subsections. It is worth noting that in all components of our evaluation, we employ the Adam optimizer with a learning rate of 0.005 for 200 iterations to compute the representative point.

\subsubsection{Quantitative Evaluation of CETaD Using Trained Siamese Network}
\begin{figure}[h]
	\includegraphics[width=\textwidth]{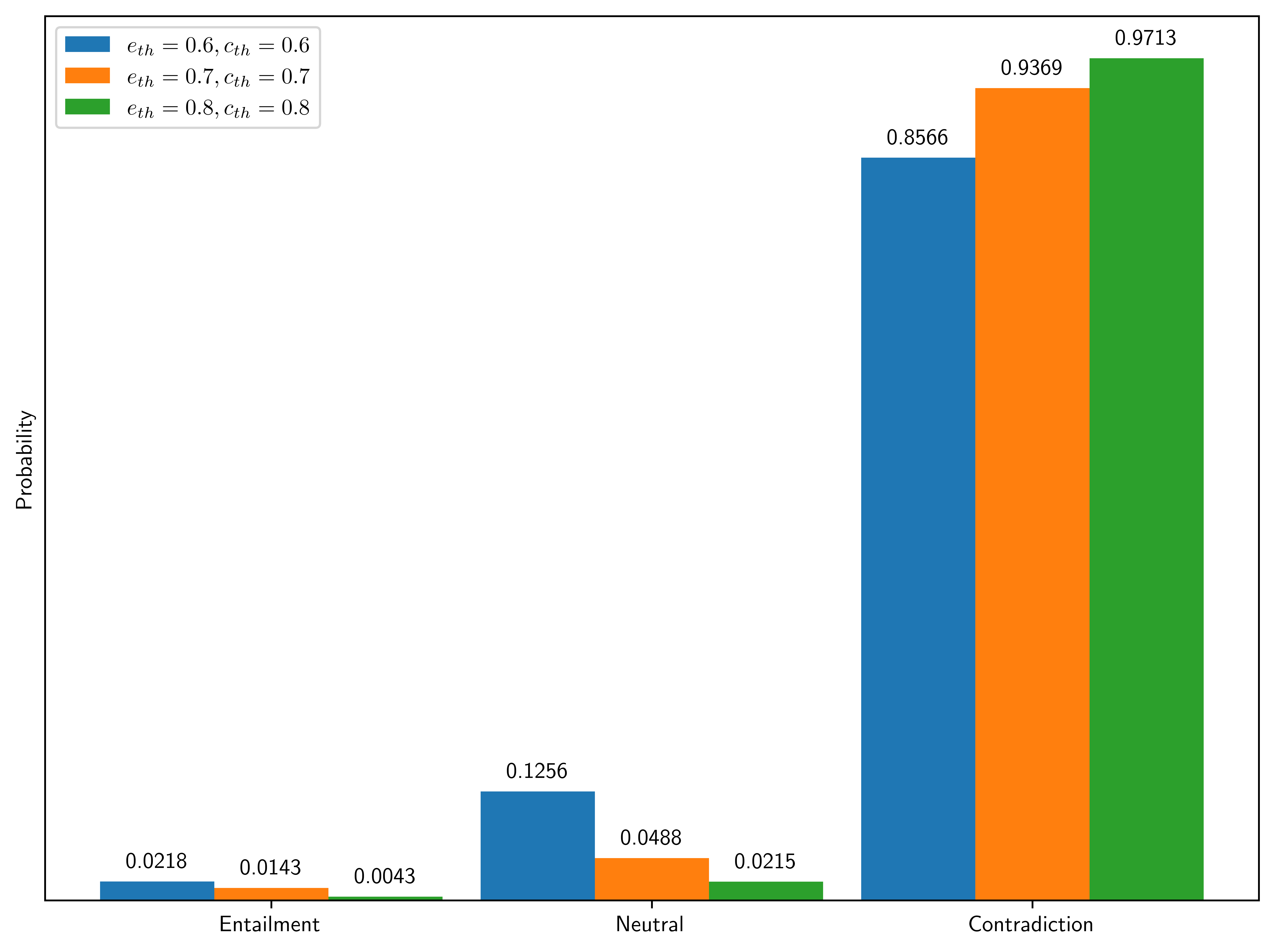}
	\centering
	\captionsetup{font=small}
	\caption{\fontsize{10pt}{11pt}\selectfont{\itshape{The average probability of the identified sentence pairs belonging to each class, considering three different parameters for $e_{th}$ and $c_{th}$. As shown, stricter parameter settings lead to an increased probability of the identified pairs being classified as contradictions.}}}
	\label{result_param_prob}
\end{figure}

\begin{figure}[h]
	\includegraphics[width=\textwidth]{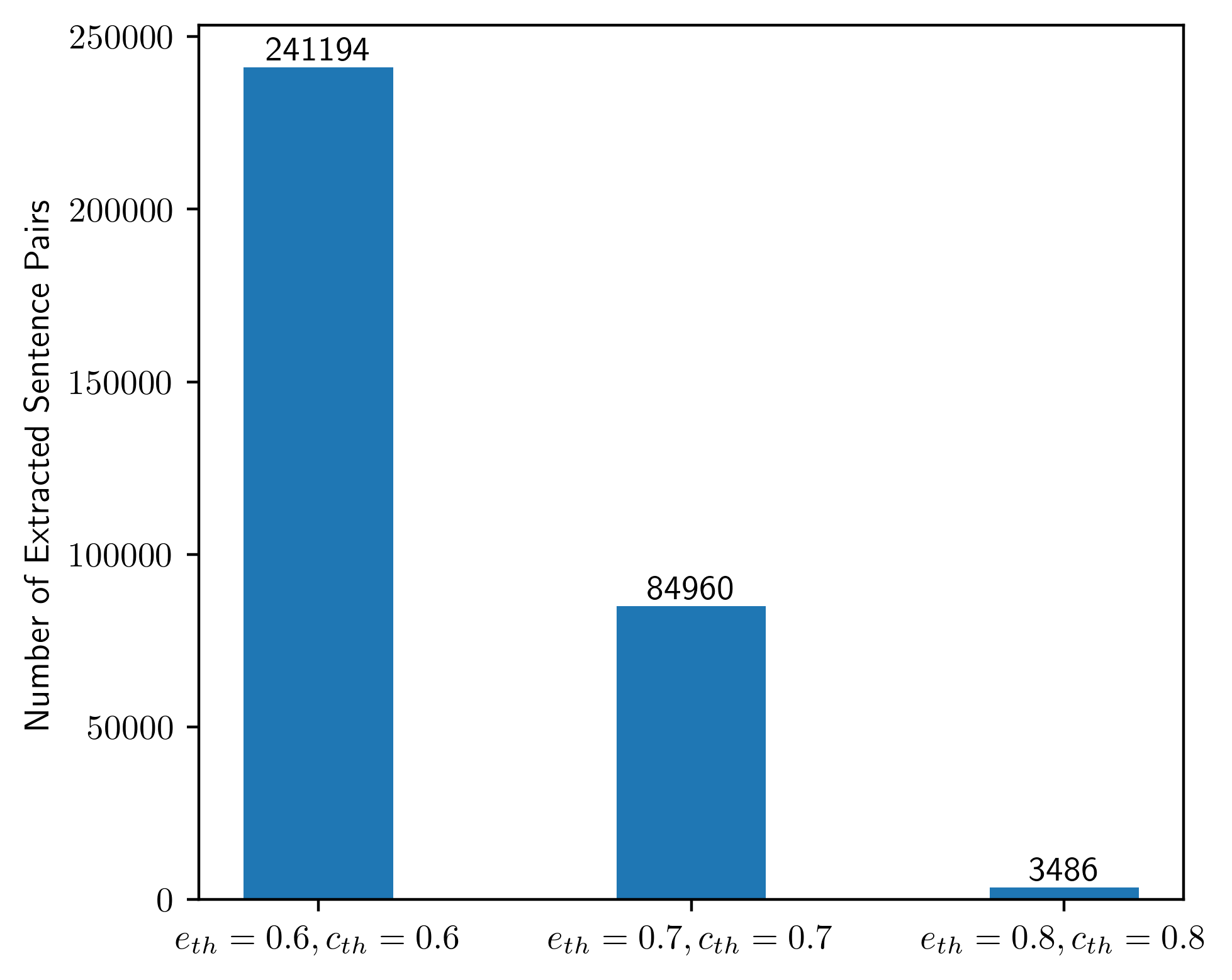}
	\centering
	\captionsetup{font=small}
	\caption{\fontsize{10pt}{11pt}\selectfont{\itshape{The number of identified sentence pairs for different values of the parameters $e_{th}$ and $c_{th}$. As shown, stricter parameter settings result in retrieving fewer sentence pairs.}}}
	\label{result_param_number}
\end{figure}

In this experiment, we consider the corpus contained in the Check-COVID \cite{check-covid} fact-checking datasets as the target corpus and apply CETaD to it. The extracted sentence pairs are then fed into the trained Siamese neural network to estimate the probability of each pair belonging to one of the three classes. Finally, we compute the average of the predicted class probabilities. We repeat this procedure for three different configurations of the parameters $e_{th}$ and $c_{th}$, and the resulting performance is presented in Figure \ref{result_param_prob}. Additionally, the number of extracted pairs corresponding to each parameter setting is reported in Figure \ref{result_param_number}.

As illustrated in Figure \ref{result_param_prob}, the Siamese network assigns a very high probability to the contradiction class for the extracted sentence pairs. Moreover, stricter settings of the parameters $e_{th}$ and $c_{th}$ lead to an increase in the predicted probability of contradiction. Additionally, as shown in Figure \ref{result_param_number}, more stringent parameter choices result in a smaller number of retrieved sentence pairs. These results indicate that if the ground truth is the Siamese network itself and the goal is to discover sentences from the corpus that are classified as contradictory by this model, CETaD can effectively accomplish this task.

\subsubsection{Quantitative Evaluation of CETaD Using Fact-Checking Datasets}
In this section, we incorporate claims labeled Refuted specifically those that can be contradicted by a single sentence within the corpus into the dataset's corpus. Our objective is to extract each inserted claim along with the corresponding sentence that refutes it. In essence, we consider a refuted claim and the evidence responsible for its refutation as a contradictory pair.

We employ the Check-COVID dataset and inject into the corpus those claims labeled Refute that are contradicted by a single corresponding sentence within the corpus. This process results in a corpus in which certain sentences are in direct contradiction with one another. Summary statistics for this constructed corpus are provided in Table \ref{check_covid_stats}.

Despite the development of various fact-checking and NLI models, we found no existing method capable of extracting contradictory sentence pairs directly from a corpus. Therefore, we compare the performance of our proposed model against a random baseline. To compare the performance of CETaD with the random baseline, we multiply the number of retrieved sentence pairs by CETaD with the predicted probability of each pair being contradictory. This allows us to quantify how much better CETaD performs than a random model in identifying contradictory pairs within the corpus.

\begin{figure}[h]
	\includegraphics[width=\textwidth]{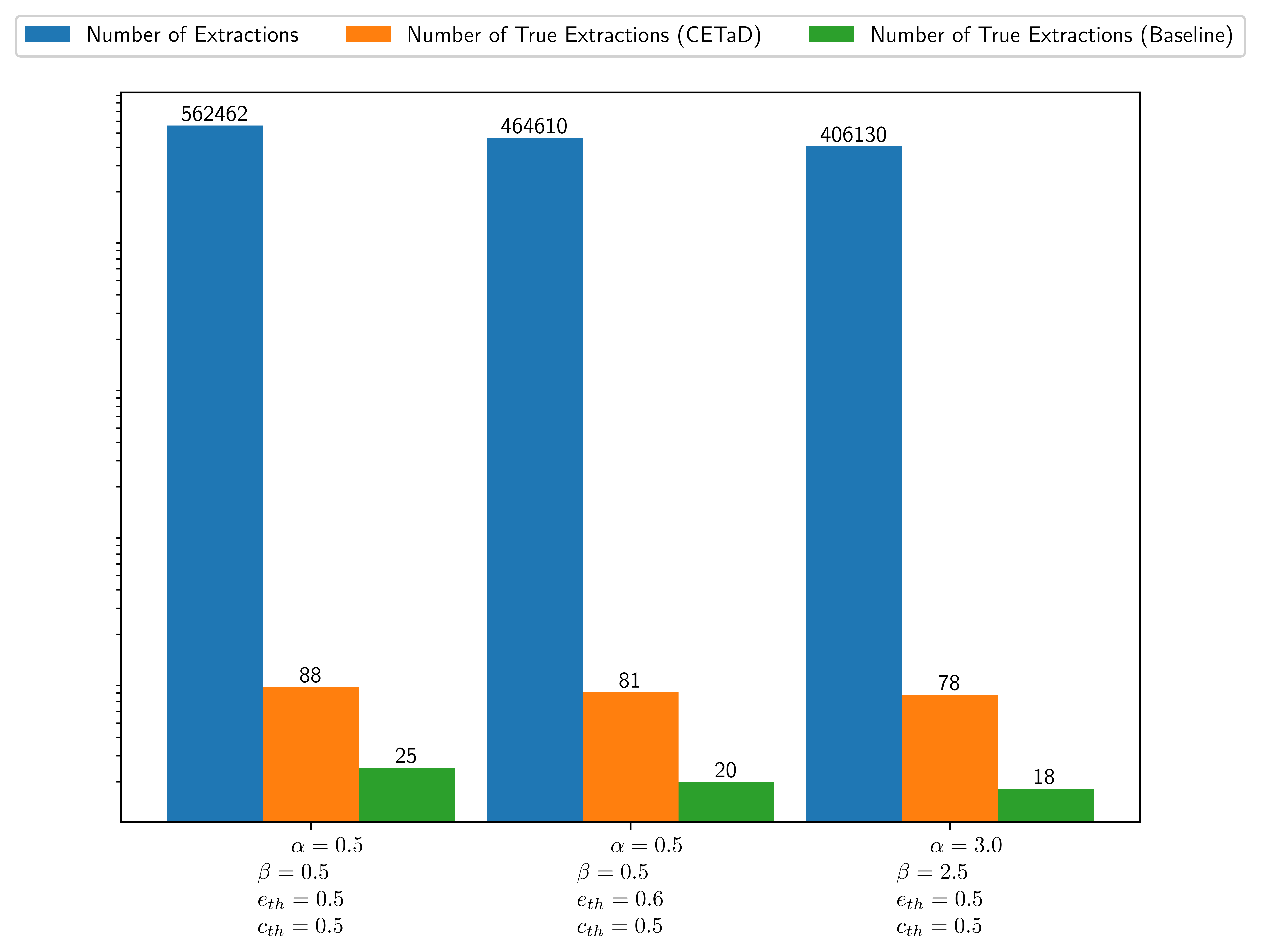}
	\centering
	\captionsetup{font=small}
	\caption{\fontsize{10pt}{11pt}\selectfont{\itshape{Total Number of Retrieved Pairs and Number of Correctly Retrieved Pairs Compared to the Baseline for Parameter Configurations Yielding the Highest Absolute Improvement.}}}
	\label{result_absolut_checkcovid}
\end{figure}

Using greedy search over the parameters $e_{th}$, $c_{th}$, $\alpha$, and $\beta$, we identify configurations that yield the largest absolute difference over the baseline. Figure \ref{result_absolut_checkcovid} reports CETaD performance for parameter settings that achieve the highest absolute gains compared to the baseline. Although the performance of CETaD is better than that of a random model, as illustrated, the number of extracted sentence pairs is very large, which can pose a challenge for the practical use of CETaD. This underscores the necessity of employing sorting measures.

\begin{figure}[h]
	\includegraphics[width=\textwidth]{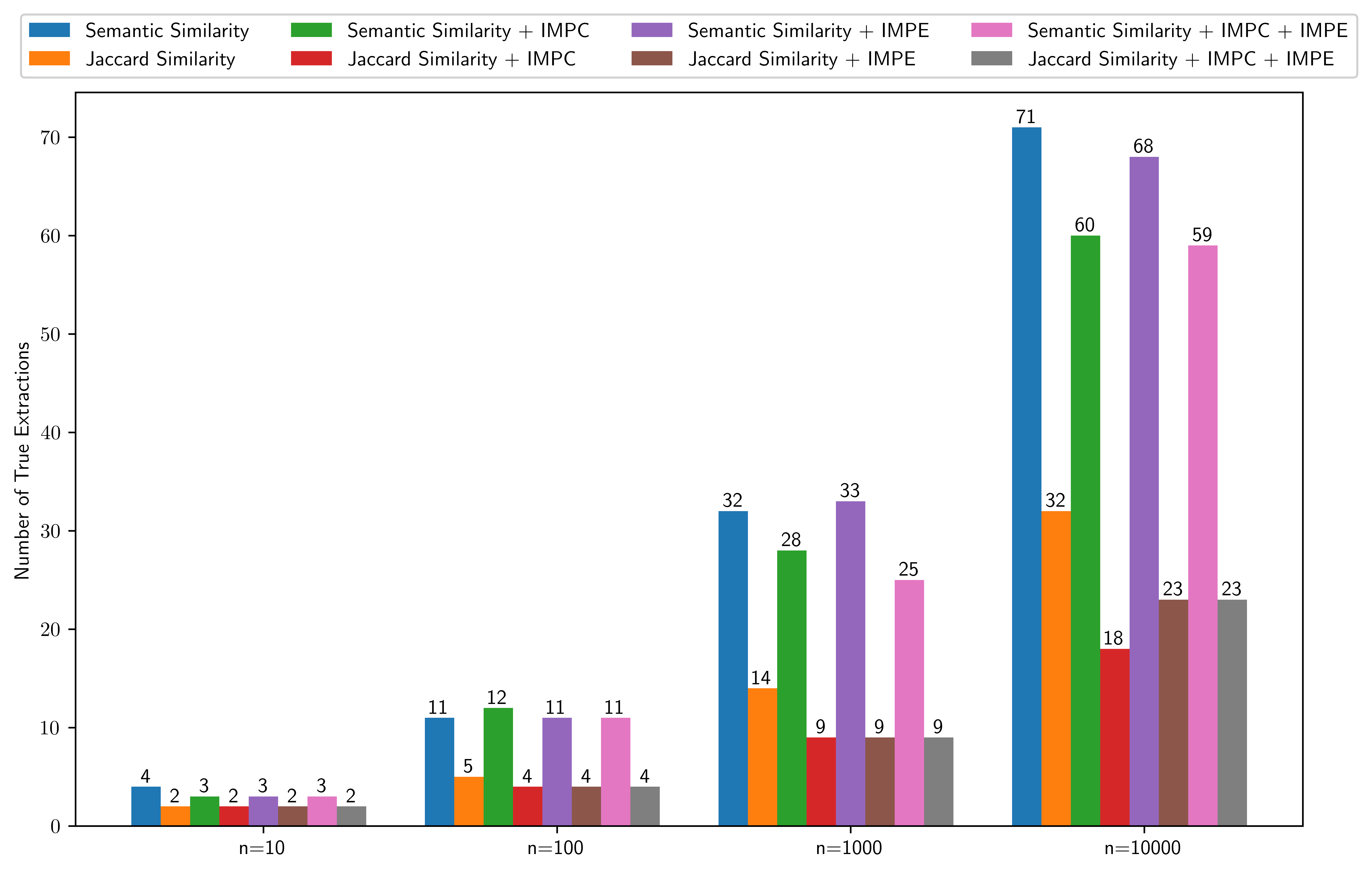}
	\centering
	\captionsetup{font=small}
	\caption{\fontsize{10pt}{11pt}\selectfont{\itshape{Number of Correctly Retrieved Pairs in the Top-n Results After Ranking with the Proposed Metrics for Four Different Values of $n$}}}
	\label{sort_checkcovid}
\end{figure}

In \autoref{sort_checkcovid}, the number of correctly extracted contradictory sentence pairs among the top $n$ retrievals is shown for different values of $n$ after sorting sentence pairs using various measures and their combinations. We have employed two types of similarity: Jaccard similarity and semantic similarity using a neural network model\footnote{The model available at huggingface.co/sentence-transformers/all-MiniLM-L6-v2 was used.}. As illustrated, the similarity measure - particularly semantic similarity - has been highly effective in prioritizing contradictory sentences. The IMPC and IMPE measures, with few exceptions, have not shown a positive impact. This may be attributed to the fact that, in constructing claims labeled as refuted in the CheckCovid dataset, biased words such as "no," "not," and "neither" have been used.
\begin{table}[ht]
	\renewcommand{\arraystretch}{1.5}
    \centering
    \setlength\tabcolsep{6pt}
    \begin{tabular}{ |l|l| }
        \hline
        Number of sentences in the corpus & 3769  \\ \hline  %% A tabular row ends with \\
        Number of contradictory sentence pairs
        & 
        310 \\ \hline 
        Number of recoverable sentence pairs
        &
        $\binom{3769}{2} = 7100796$ \\  \hline 
        Probability that a pair of random sentences is contradictory
        &
        $4.37 \times 10^{-5}$ \\ \hline
    \end{tabular}
    %\captionsetup{font=small}
    \caption{\fontsize{10pt}{11pt}\selectfont{\itshape{Statistical Summary of the Constructed Corpus Using the Check-COVID Dataset}}}
    \label{check_covid_stats}
\end{table}

\subsection{Evaluation of CETaD on Real World Data }
\begin{figure}[h]
	\includegraphics[width=\textwidth]{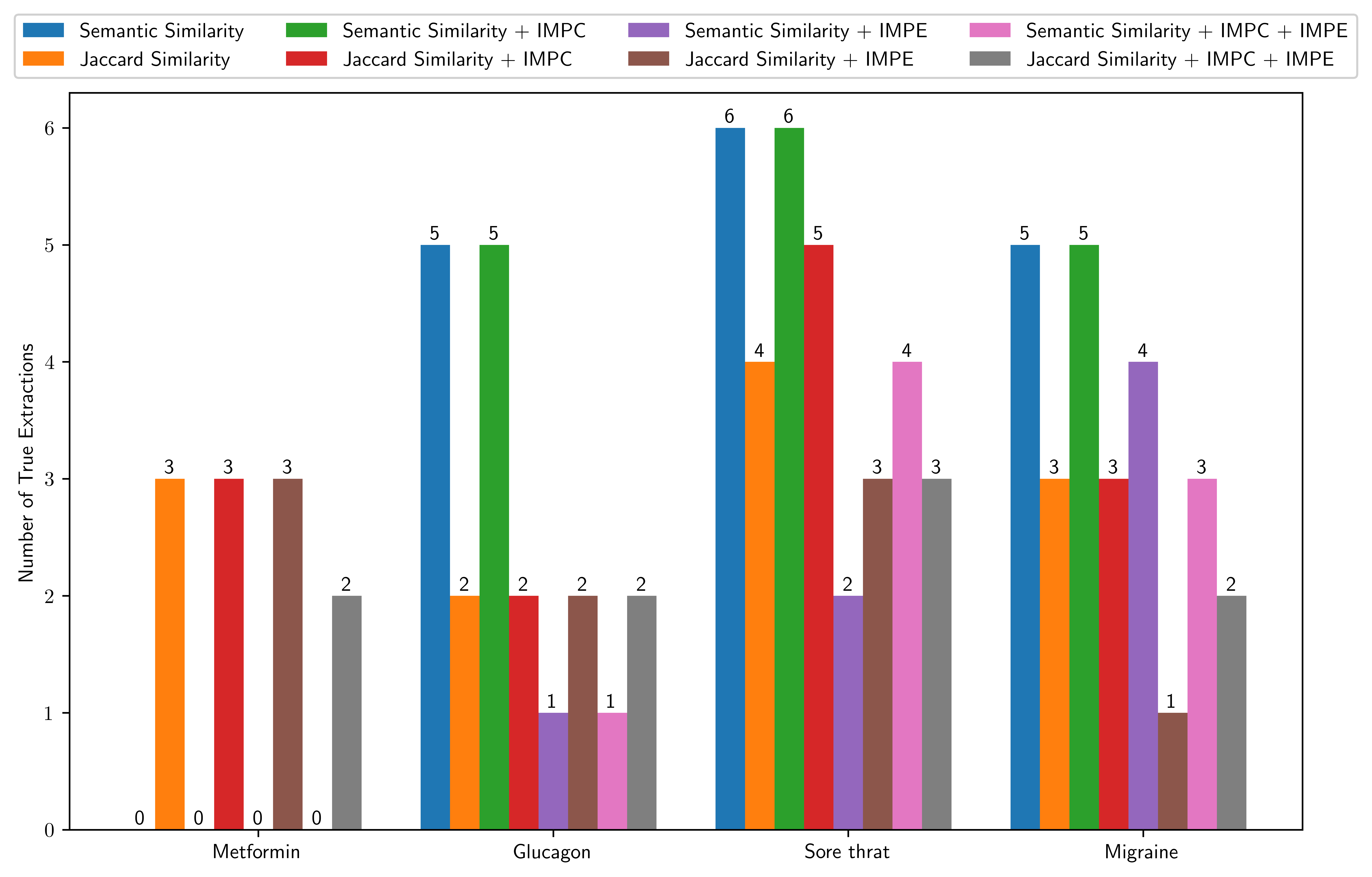}
	\centering
	\captionsetup{font=small}
	\caption{\fontsize{10pt}{11pt}\selectfont{\itshape{The number of contradictory sentence pairs identified by the language model among the top 10 retrievals for two medications (insulin and metformin) and two diseases (sore throat and migraine).}}}
	\label{pubmed_n10}
\end{figure}

\begin{figure}[h]
	\includegraphics[width=\textwidth]{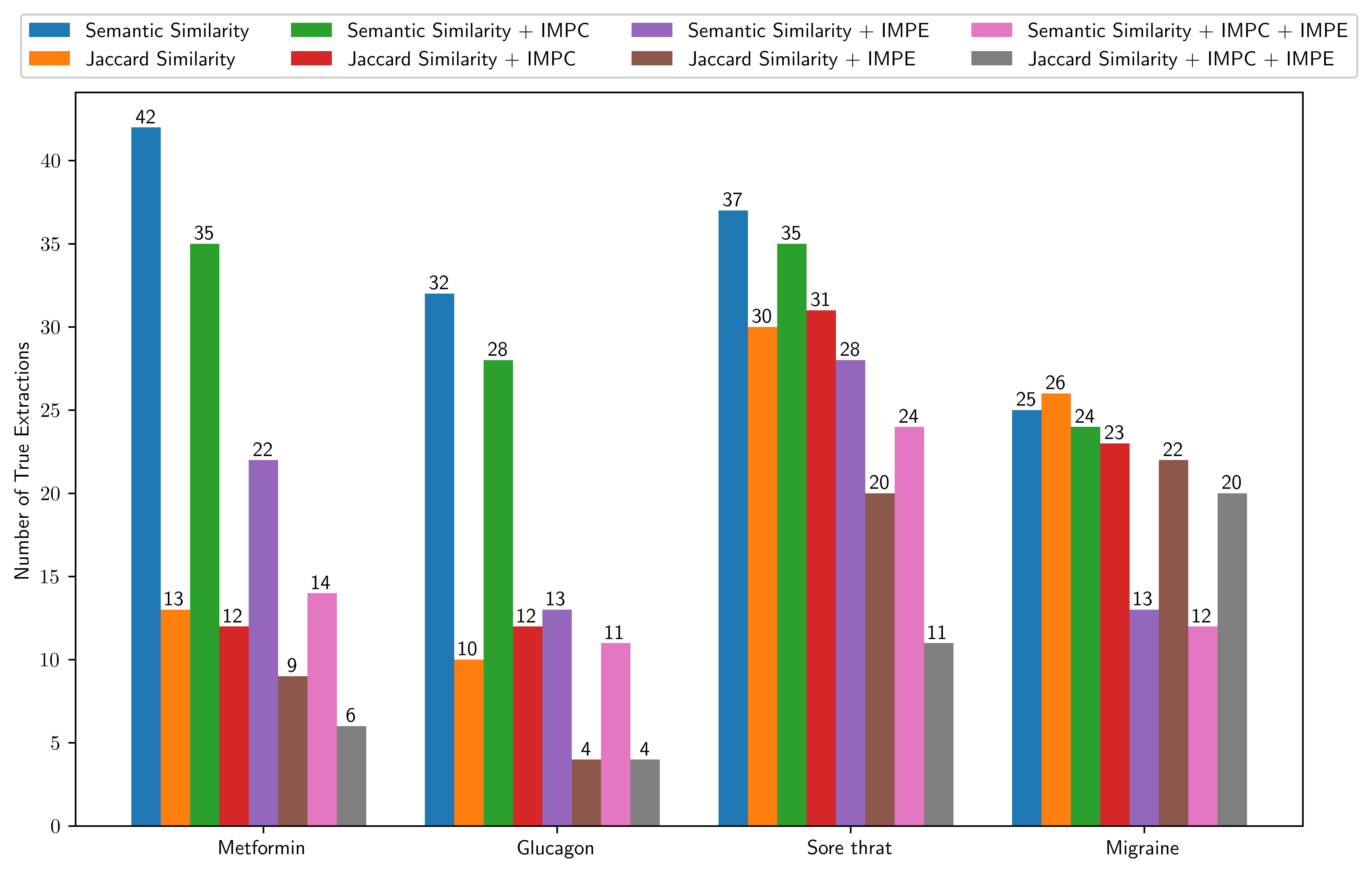}
	\centering
	\captionsetup{font=small}
	\caption{\fontsize{10pt}{11pt}\selectfont{\itshape{The number of contradictory sentence pairs identified by the language model among the top 100 retrievals for two medications (insulin and metformin) and two diseases (sore throat and migraine).}}}
	\label{pubmed_n100}
\end{figure}

To evaluate CETaD on real-world text, we analyze PubMed abstracts published from 2022 onward. These abstracts are filtered based on the presence of drug or disease names and are subsequently treated as the target corpus for CETaD.  After applying CETaD to the obtained corpus, we employed a large language model (LLM)\footnote{We have used gpt-4o-mini.} and provided the retrieved sentence pairs to the model, requesting it to determine the presence or absence of contradiction between them. We performed this analysis for two medications (metformin and insulin) and two diseases (migraine and sore throat). Subsequently, after ranking the sentences using various measures, Figures \ref{pubmed_n10} and \ref{pubmed_n100} present the number of contradictory sentences identified by the LLM among the top 10 and top 100 retrievals, respectively. As illustrated, the similarity measure - particularly semantic similarity - demonstrates highly positive performance and is capable of assigning higher priority to contradictory sentence pairs. Furthermore, through qualitative analysis of the retrieved sentences, we arrived at the following findings.


\begin{itemize}
	\item Although the IMPE and IMPC measures did not yield notably positive numerical results, it can be argued that these measures assign low scores to sentences that are retrieved merely due to biases and do not convey specific information. For instance, the two sentences "Funding None" and "No patient died" received the lowest IMPC scores and do not convey significant information.
	\item A common pattern exists in the abstracts of academic papers, in which a limitation of prior work is stated in one sentence, and the subsequent sentence describes how this limitation is addressed in the presented study. If these two sentences are considered independently within a corpus, they are contradictory. Some of the sentence pairs retrieved by CETaD follow this pattern. This indicates that CETaD has effectively leveraged the knowledge embedded in NLI models. The first row of \autoref{examples} presents an example of such a retrieval.
	\item Some sentences have been retrieved due to the specific definition of contradiction in NLI. In NLI, shared entities between two sentences are treated as a single entity. However, in a text corpus, shared entities between two sentences may refer to two distinct entities. The example shown in the second row of \autoref{examples} illustrates such a retrieval. If the "authors" in the two sentences are considered to be the same group of authors, then the two sentences can be regarded as contradictory.
	\item Some of the retrieved sentence pairs appear to be contradictory and may be useful for researchers in the medical field. The sentences in the third and fourth rows of \autoref{examples} are examples of such pairs.
\end{itemize}

\begin{table}[ht]
	\renewcommand{\arraystretch}{1.5}
	\centering
	\setlength\tabcolsep{6pt}
	\begin{tabular}{ |p{0.45\linewidth}|p{0.45\linewidth}|}
		\hline
		Sentence 1 & Sentence 2 \\ \hline  %% A tabular row ends with \\
		This trial aimed to evaluate the short-term effect of 0.3 mg PEG-Loxe, injected subcutaneously once weekly, for weight management in overweight or obese patients with T2DM.
		& 
		However, no clinical trials have been designed to determine the effect of 0.3 mg PEG-Loxe on weight loss in overweight or obese patients with T2DM.
		\\ \hline 
		The authors present the case of a 23-year-old patient with a history of childhood medulloblastoma and prior ventriculoperitoneal shunt (VPS), chemotherapy, and CSI who presented with headaches and new-onset seizures.
		&
		The authors present the case of a 39-year-old woman who was diagnosed with VSS.
		\\  \hline 
		The duration of diabetes mellitus, the duration of metformin intake, and the dose of metformin were statistically significant (p-value = 0.05) among the variables associated with diabetes mellitus and vitamin B12 deficiency
		&
		Dose and duration of metformin treatment, peripheral neuropathy and anemia were not associated with vitamin B12 deficiency.
		\\ \hline
		In conclusion, GLP-1 RAs significantly reduce cardiovascular mortality, all-cause mortality, nonfatal MI, and stroke, with minor effects on hospitalization due to heart failure.
		&
		As compared with the placebo, GLP-1 RAs did not improve major adverse cardiovascular events (MACE) which include cardiovascular (CV) mortality and heart failure (HF) hospitalizations, our primary outcome.
		\\ \hline
	\end{tabular}
	%\captionsetup{font=small}
	\caption{\fontsize{10pt}{11pt}\selectfont{\itshape{Example sentences found with CETaD.}}}
	\label{examples}
\end{table}
\section{Conclusions and Future Work}
Detecting contradictions in text can play a significant role in identifying rumors on social media, detecting fake news, and recognizing false or misleading scientific statements. In this paper, we proposed CETaD as a method for discovering contradictory sentence pairs from textual corpuses. While many models have been developed for detecting contradictions between two sentences, their application to extracting contradictions directly from texts has not been studied. The simplest approach would be to apply these models to all possible sentence pairs and determine whether a contradiction exists. However, this brute-force strategy is extremely time-consuming and practically infeasible.

In CETaD, we first train a siamese network on NLI data. Then, using this network, we embed the target texts. Our core assumption is that if one sentence has an entailment relation with a representative point in the embedding space, and another sentence has a contradiction relation with the same point, then the two sentences themselves are contradictory. By applying CETaD and retrieving the identified contradictory pairs, we observed that these pairs are indeed classified as contradictions by the siamese network. Nevertheless, due to dataset-specific biases in NLI corpora, such contradictions may not always exist at a true semantic level. To mitigate the effect of these biases, we proposed prioritization criteria for ranking the discovered contradictory pairs.

For future work, a promising direction is the construction of a text corpus specifically designed from the outset for the purpose of identifying contradictory sentence pairs. Additionally, exploring alternative strategies for selecting representative points, as well as further analyzing the behavior of the Siamese network in representative-point selection, constitute important avenues for advancing CETaD.
\section{Declarations}
\subsection{Conflict of Interest}
All authors declare that they have no conflicts of interest.
\subsection{Use of AI}
The authors used ChatGPT and Deepseek, to assist in writing the manuscript in English, ensuring clarity, correct grammar, and spelling.

\end{document}